%% file: main.tex
\documentclass[10pt]{article}
\usepackage[accepted]{tmlr}

\usepackage{graphicx}
\usepackage{amsmath,amssymb}
\usepackage{booktabs}
\usepackage{multirow}
\usepackage{placeins}
\usepackage{float}
\usepackage{microtype}
\usepackage{xcolor}
\usepackage{url}
\usepackage{pifont}
\usepackage[most]{tcolorbox}
\definecolor{linkblue}{rgb}{0.12,0.36,0.62}
\definecolor{takeawaybg}{gray}{0.96}
\definecolor{takeawayframe}{gray}{0.32}
\usepackage[breaklinks]{hyperref}
\hypersetup{
  colorlinks=false,
  linkbordercolor={1 0 0},
  citebordercolor={0 1 0},
  urlbordercolor={0 1 1},
  pdfborder={0 0 1},
  pdftitle={Before Explicit Patch-Level Correspondence: A Controlled Audit of Aggregation in Cross-View Assembly-State Matching},
  pdfauthor={Xinyue Fang, Dong Huang, Aoqian Zhang, Shuzhi Sam Ge}
}
\renewcommand{\bottomfraction}{0.95}
\renewcommand{\textfraction}{0.05}

\def\month{11}
\def\year{2026}
\def\openreview{\url{https://openreview.net/forum?id=kB1gGsmS7G}}
\newcommand{\method}{PartMetric}
\newcommand{\pp}{\,pp}
\newcommand{\artifacturl}{\url{https://github.com/research-artifacts2026/assembly-dynamics}}

\title{Before Explicit Patch-Level Correspondence: A Controlled Audit of Aggregation in Cross-View Assembly-State Matching}
\author{\name Xinyue Fang \email xinyue.fang@u.nus.edu\\
\name Dong Huang \email dong.huang@u.nus.edu\\
\name Aoqian Zhang \email aoqian@u.nus.edu\\
\name Shuzhi Sam Ge \email samge@nus.edu.sg\\
\addr National University of Singapore, Singapore}

\begin{document}
\maketitle
\begingroup
\renewcommand{\thefootnote}{\fnsymbol{footnote}}
\footnotetext[1]{Large language models were used for language editing, code assistance,
and manuscript organization. All experimental design choices, executions, reported
results, and scientific claims were independently inspected and verified by the
authors, who take full responsibility for the manuscript.}
\endgroup

\begin{abstract}
Frozen visual encoders can struggle when views differ in room, viewpoint,
actor, or appearance, while the decision hinges on a small assembly-state
change. This raises a diagnostic question: is the discriminative evidence
absent from the frozen representation, or is it simply not exploited by a
clip-global descriptor before finer-grained comparison is introduced?
On IKEA-Bench D1, we compare clip-global descriptors, patch-derived
frame-similarity statistics, a raw-patch composite, and PartMetric under a
fixed frozen-image-encoder protocol with product-disjoint evaluation.
The frame-centroid variant adds similarities between spatially averaged patch
descriptors to the same global features, without explicit patch assignment.
With DINOv2-L frozen, the clip-global classifier reaches 58.29\% D1 accuracy.
A separately fitted classifier given the same global features plus
frame-centroid similarity statistics reaches 64.57\%, compared with 66.86\%
for the raw-patch composite. Thus, adding frame-similarity statistics
recovers the majority of the point-estimate improvement in this comparison.
This is a descriptor-level finding, not an isolated effect of aggregation
timing. PartMetric, the supervised configuration introduced here, learns
token selection and a local metric from training-only localization and
identity annotations. Its additional gain over the raw-patch composite is
uncertain on IKEA-Bench D1 and supported on the matched Assembly101 adaptation.
The global-to-centroid point-estimate ordering recurs with DINOv2-B and on
two disjoint Assembly101 subsets, although the outcome-blind confirmation
is statistically uncertain. CLIP and video-to-manual matching do not
reproduce the pattern reliably. Overall, the results show that simple
patch-derived frame statistics can capture much of the improvement associated
with finer-grained descriptors in the studied DINOv2 settings, while also
identifying clear limits to this effect.
\end{abstract}

\noindent\textbf{Code and artifacts.} \artifacturl

\section{Introduction}
\label{sec:intro}

\begin{figure*}[t]
  \centering
  \includegraphics[width=\textwidth]{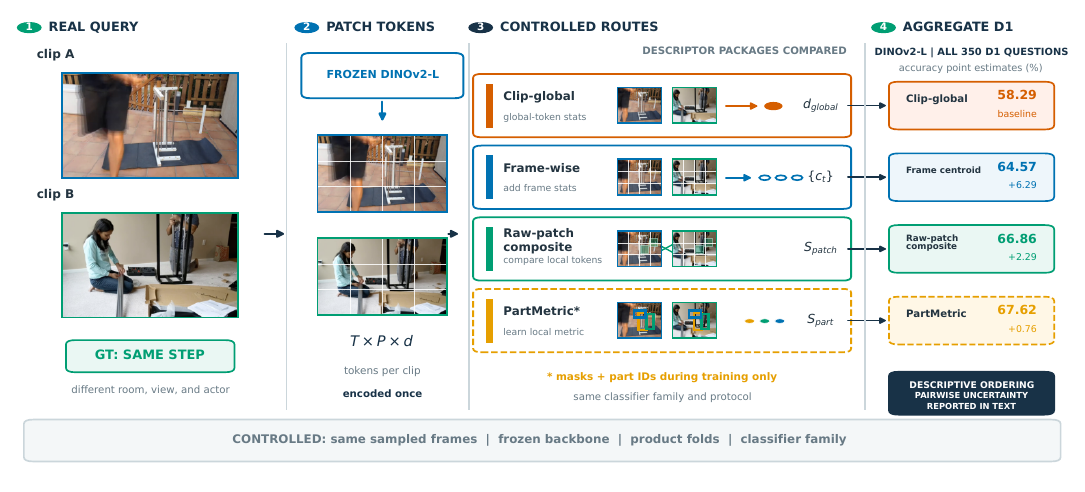}
  \caption{\textbf{Four classifier inputs for IKEA-Bench D1.} Each descriptor has a separately fitted classifier, using the same sampled frames, frozen backbone, folds, and classifier family. PartMetric also uses training-only part annotations. The frame-wise route uses frame-centroid features. Values and increments are point estimates over all 350 D1 questions, with a three-seed mean for PartMetric. The centroid--global contrast is supported, whereas the raw-patch--centroid and PartMetric--raw-patch intervals cross zero (Sections~\ref{sec:rq1} and~\ref{sec:rq3}). The example is illustrative.}
  \label{fig:method}
\end{figure*}

\paragraph{Problem and gap.}
Two videos can show the same assembly state while sharing almost no global
appearance: the room, camera, assembler, tools, furniture color, and degree of
occlusion may all change. Conversely, adjacent steps filmed by a fixed camera
can look nearly identical even though one brace or fastener has been added.
This ambiguity is the visual core of assembly guidance. A system cannot align
video to a manual diagram unless its representation preserves evidence about
the assembly state, but it is unclear where that evidence becomes unavailable.

This raises a diagnostic question: how much does adding patch-derived
frame-similarity information help beyond a clip-global descriptor, before
introducing explicit patch assignment or local supervision? A benefit would
show that the frozen representation contains useful information not exploited
by the chosen global baseline. It would not by itself establish that pooling
timing caused the difference, because the compared classifier inputs also
differ in token source and summary statistics.

IKEA-Bench measures assembly-state matching \citep{liu2026ikeabench}.
D1 (Cross-View Matching) asks if two clips show the same step.
T1 (Step Recognition) asks which manual diagram matches a clip.

Across the
benchmark's zero-shot evaluation, the best open VLM reaches 63.7\% on D1 and
the best proprietary model 71.1\%. These zero-shot scores provide context
for our comparison of task-trained classifiers. D1 lets us study video-to-video
state discrimination before testing video-to-manual matching on T1.

\paragraph{Research questions.}
We ask three research questions (RQs).
\textbf{RQ1.} Does adding similarities between frame-level patch averages
improve D1 classification over clip-global features?
\textbf{RQ2.} Does the gain extend across encoders, assembly datasets, and
video-to-manual matching?
\textbf{RQ3.} Does comparing individual patches improve on frame centroids,
and does learning local features with part annotations improve on raw patches?

\paragraph{Descriptors compared.}
A \emph{descriptor} is the feature vector supplied to the downstream
classifier. A \emph{frame-global token} summarizes a whole frame, while
patch tokens represent regions within it. Clip-global features pool the
whole-frame tokens across time. A \emph{frame centroid} averages the patch
tokens within one frame. The frame-centroid descriptor adds five summaries
of similarities between these patch averages to the six global pair features. Frozen patch tokens are known to provide
transferable visual features \citep{oquab2024dinov2}.

The raw-patch composite compares sets of individual patches.
\emph{PartMetric} is the supervised configuration introduced in this
study. It combines established patch-matching operations with a learned
foreground selector and a 128-D part-identity metric. Instance masks and
within-product part identities from IKEA Manuals at Work (IMAW)
\citep{liu2024ikeawork} train the local components. At inference, the
configuration uses only RGB inputs. Each descriptor has a separately fitted
classifier within the same folds and classifier family.
Figure~\ref{fig:method} previews the four descriptors and their D1 accuracies.

\begin{samepage}
\noindent\textbf{Contributions.}
\begin{itemize}
  \item \textbf{Frozen patches retain state evidence that a clip summary misses (RQ1).}
  With either frozen DINOv2 encoder on D1, frame-centroid similarities recover
  most of the observed gain from clip-global features to the raw-patch
  composite, before patch assignment or part supervision.

  \item \textbf{The centroid gain has a limited empirical scope (RQ2).}
  Positive point estimates recur on both Assembly101 subsets, with
  uncertainty on the independent subset. The gain is smaller for concentrated
  Assembly101 changes, while CLIP and T1 leave broader transfer unresolved.

  \item \textbf{A raw-patch reference changes how local supervision is assessed (RQ3).}
  PartMetric's gain over clip-global features includes access to patch information.
  Its additional gain over raw patches is uncertain on IKEA-Bench D1 and
  supported on the matched Assembly101 adaptation.
\end{itemize}
\end{samepage}

\section{Rationale for the Comparisons}
\label{sec:headline}
\suppressfloats[t]

Table~\ref{tab:ladder} compares four classifier inputs to ask which visual
information helps assembly-state matching. The clip-global--frame-centroid
comparison asks what patch averages add beyond a clip summary. The raw-patch
composite asks what is gained from retaining individual tokens and provides
the reference for assessing PartMetric's full supervised configuration.
Each input has a separately fitted classifier using the same sampled frames,
frozen encoder, folds, and classifier family.

\begin{table*}[!htbp]
\centering
\small
\setlength{\tabcolsep}{5pt}
\setlength{\belowcaptionskip}{\abovecaptionskip}
\setlength{\abovecaptionskip}{0pt}
\caption{\textbf{Downstream accuracy with four descriptors (\%).}
B/L denote frozen DINOv2-B/L. The Assembly101 columns use the 38-toy,
700-pair confirmation set and its 37-toy, 680-pair annotation-eligible subset.
PartMetric values are means $\pm$ population SD over seeds 53, 54, and 55.
PartMetric uses training-only part annotations. Bold marks the highest
displayed value per column.}
\label{tab:ladder}
\begin{tabular}{lrrrrr}
\toprule
& \multicolumn{4}{c}{Cross-view video matching} & Cross-depiction \\
\cmidrule(lr){2-5}\cmidrule(l){6-6}
Descriptor & \shortstack{IKEA\\D1-B} & \shortstack{IKEA\\D1-L} &
\shortstack{Assembly101-L\\700 pairs} & \shortstack{Assembly101-L\\680 pairs} &
\shortstack{IKEA\\T1-L} \\
\midrule
Clip-global & 59.43 & 58.29 & 75.43 & -- & 44.69 \\
Frame-centroid & 65.14 & 64.57 & 77.43 & -- & 45.94 \\
Raw-patch composite & 66.00 & 66.86 & \textbf{77.71} & 77.21 & 45.00 \\
\midrule
\shortstack[l]{PartMetric\\(training-only supervision)} &
$\mathbf{68.00\pm 1.53}$ & $\mathbf{67.62\pm 0.94}$ & -- &
$\mathbf{82.40\pm 1.01}$ & $\mathbf{49.17\pm 0.97}$ \\
\bottomrule
\end{tabular}
\end{table*}

With DINOv2-L frozen, frame-centroid features recover 6.29 of the 8.57
percentage points gained by the raw-patch composite over clip-global features.
This motivates a closer comparison of the classifier inputs. The gain could
reflect input size, token source, or how similarities are summarized and paired.
Table~\ref{tab:temporal-controls} examines these alternatives using squared
global terms, identical summaries from frame-global tokens, partial centroid
summaries, and reversed centroid pairing with global features fixed.
Dynamic time warping and ViSiL-style Chamfer provide additional matching comparisons.

\input{results/table_temporal_controls}

\paragraph{What the alternative inputs reveal.}
The expanded global input and the frame-global summaries both score below the
frame-centroid input. The original and reversed centroid pairings give the
same D1 accuracy with DINOv2-L frozen. Together, these comparisons support
the use of patch-derived frame similarities, while leaving the separate
role of aggregation timing unresolved (Section~\ref{sec:rq1}).

\FloatBarrier
\section{Related Work}

\label{sec:related}

Prior fine-grained video-similarity work already motivates comparison before aggregation. ViSiL computes regional Chamfer similarities, processes frame-to-frame similarities with a learned CNN, and aggregates them for video retrieval \citep{kordopatis2019visil}. We do not claim this principle or a new similarity operator. Our contribution is a product-disjoint assembly-state audit that compares a lightweight patch-derived frame descriptor with raw-patch and supervised local descriptors, while fixing the sampled frames, image encoder, and classifier family. Our ViSiL-style Chamfer comparison tests a related operation within this protocol; it is not a reproduction of the full trained ViSiL system.
\paragraph{Procedural and assembly video.}

Assembly datasets expose complementary aspects of physical task understanding. IKEA ASM focuses on action, object, and pose recognition during furniture assembly \citep{ben2021ikea}; Assembly101 adds synchronized ego--exo views, fine-grained actions, and mistake detection \citep{sener2022assembly101}; and HoloAssist records interactive guidance with multimodal sensing \citep{wang2023holoassist}. IAW aligns instructional diagrams to Internet videos \citep{zhang2023aligning}, while IMAW adds temporally grounded instance masks, within-product part identities, pose, and connectivity \citep{liu2024ikeawork}. IKEA-Bench turns these assets into prerequisite tests for manual-based assistance and diagnoses a substantial visual alignment bottleneck \citep{liu2026ikeabench}. We study that diagnosis rather than introducing a new dataset or language reasoner.

\paragraph{Visual correspondence across time and view.}

Self-supervised correspondence can be learned from temporal cycles, for example by treating patch transitions as a contrastive random walk \citep{jabri2020randomwalk}. Fine-grained ego--exo alignment likewise benefits from object-centric features and temporal constraints \citep{xue2023egoexo}. Frozen encoder tokens provide unusually transferable local descriptors \citep{oquab2024dinov2}, but transferability does not guarantee that repeated parts, hands, and backgrounds are ordered by assembly identity.

\paragraph{Metric learning and assignment.}

Triplet and supervised contrastive objectives use identity labels to reshape embedding neighborhoods \citep{schroff2015facenet,khosla2020supervised}. Hungarian matching solves the resulting one-to-one assignment problem exactly \citep{kuhn1955hungarian}; bipartite matching has also become a standard way to enforce unique set predictions in detection \citep{carion2020detr}. We separate them experimentally instead of attributing their combined gain to ``matching.'' Learned local matchers such as SuperGlue and LoFTR couple contextual descriptors with assignment for geometric image correspondence \citep{sarlin2020superglue,sun2021loftr}; our setting instead asks which minimal set operation supports clip-level state discrimination when the backbone is frozen. This distinction complements recent object-centric work that replaces learned dynamics with explicit correspondence when identities are already preserved \citep{li2026groundedcorrespondence}. Local and temporally structured video similarity is not new: LAMV learns temporal alignment layers \citep{baraldi2018lamv}, ViSiL aggregates fine-grained frame--region similarities \citep{kordopatis2019visil}, and Drop-DTW aligns sequences differentiably while excluding unmatched elements \citep{dvornik2021dropdtw}. In contrast, our study holds product splits, frozen backbones, and the downstream classifier family fixed while changing the information preserved before matching.

\paragraph{Privileged information and cross-depiction transfer.}

Learning using privileged information formalizes training signals that are unavailable at test time \citep{vapnik2009privileged}; generalized distillation extends this idea to modern representation transfer \citep{lopezpaz2016distillation}. Recognizing content across photographs, drawings, and artwork is a separate cross-depiction problem \citep{cai2015crossdepiction}; sketch retrieval similarly benefits from features and retrieval criteria that account for the level of abstraction \citep{koley2024sketchabstraction}. The transfer experiment evaluates whether a metric learned from photographic parts remains useful for manual diagrams.

\section{Controlled Representation Interventions}

\label{sec:method}

Table~\ref{tab:representation-guide} summarizes what each descriptor
gives the classifier. The comparisons use the same sampled frames, frozen
backbone, folds, and classifier family. All configurations use RGB-only
inference. PartMetric uses localization and part identities during training.

\begin{table*}[t]
\centering
\small
\setlength{\tabcolsep}{5pt}
\setlength{\belowcaptionskip}{\abovecaptionskip}
\setlength{\abovecaptionskip}{0pt}
\caption{\textbf{Four descriptors and their inputs.} The descriptors
differ in which features they compare. Inference uses RGB only.}
\label{tab:representation-guide}
\begin{tabular}{@{}p{0.15\textwidth}p{0.24\textwidth}p{0.34\textwidth}p{0.18\textwidth}@{}}
\toprule
Descriptor & Input change & Evidence compared & \shortstack[l]{Training-only\\supervision} \\
\midrule
Clip-global & Reference & Four pooled frame-global blocks & -- \\
Frame-centroid & Add five similarity statistics & One spatial patch mean per frame & -- \\
\shortstack[l]{Raw-patch\\composite} & Preserve spatial tokens & 64 frozen tokens per frame & -- \\
PartMetric & Learn token selection and metric & Top-16 projected tokens per frame & \shortstack[l]{Localization +\\identity} \\
\bottomrule
\end{tabular}
\end{table*}

\subsection{Problem Setup and Leakage Boundary}

Let a clip $V=(I_1,\ldots,I_T)$ contain sampled RGB frames. D1 receives two
clips from the same product and predicts whether they depict the same assembly
step. T1 asks which of three or four candidate manual diagrams matches a
clip. We use five deterministic folds over product names. For outer
fold $k$, every privileged frame, part instance, D1 pair, and T1 training
question associated with a held-out product is excluded from training. The
model never sees masks or part strings for a held-out product.

Privileged supervision comes from IMAW. It consists of RGB frames, instance
masks $M_{f,j}$, and a part-group string $c_{f,j}$ that is canonical only
within a product. These strings do not define a universal ontology. The
evaluation therefore tests empirical transfer to unseen products, not
zero-shot recognition of globally named part classes.

\subsection{Clip-global and Frame-centroid Descriptors}

Let $q_t$ denote the frozen frame-global token and
$X_t=\{x_{t,i}\}_{i=1}^{P}$ the patch tokens at frame $t$. With
$w=\min(2,T)$, the clip-global descriptor forms four blocks that summarize the
whole clip, its first and last two frames, and their change,
\begin{equation}
b_0=\operatorname{mean}_{t}q_t,\quad
b_1=\operatorname{mean}_{t\leq w}q_t,\quad
b_2=\operatorname{mean}_{t>T-w}q_t,\quad b_3=b_2-b_1,
\end{equation}
each $\ell_2$-normalized before comparison. Let $\mathbf{b}(V)=[b_0;b_1;b_2;b_3]$ for
clip $V$. For clips $A$ and $B$, the six-dimensional global pair descriptor is
\begin{equation}
d_{\mathrm{global}}=
[\cos(b_0^A,b_0^B),\ldots,\cos(b_3^A,b_3^B),
\operatorname{mean}|\mathbf{b}(A)-\mathbf{b}(B)|,\|\mathbf{b}(A)-\mathbf{b}(B)\|_2].
\end{equation}
The frame-centroid descriptor computes
$c_t=P^{-1}\sum_i x_{t,i}$ and $s_t=\cos(c_t^A,c_t^B)$, then appends
\begin{equation}
u_{\mathrm{centroid}}=
[\operatorname{mean}_t(s_t),\operatorname{std}_t(s_t),s_1,s_T,s_T-s_1]
\end{equation}
to obtain the 11-dimensional classifier input
$d_{\mathrm{frame}}=[d_{\mathrm{global}};u_{\mathrm{centroid}}]$. Averaging
patch tokens discards their spatial arrangement within each frame. The
classifier receives five summaries of the resulting frame similarities.
The comparison changes the token source and the classifier features
together, leaving the effect of aggregation timing unresolved.

\begin{table}[!htbp]
\centering
\small
\setlength{\tabcolsep}{5pt}
\setlength{\belowcaptionskip}{\abovecaptionskip}
\setlength{\abovecaptionskip}{0pt}
\caption{\textbf{Descriptor dimensionality for the D1 audit.} Dimensions count
classifier features, excluding its intercept, not encoder embedding width.
The raw-patch and PartMetric local-only inputs are 10-D; each single-rule
variant contributes five local features (11-D with global). The composite
retains two of the five centroid summaries. The quadratic expansion tests
one way to increase the number of global features.}
\label{tab:descriptor-dimensions}
\begin{tabular}{@{}p{0.24\linewidth}p{0.54\linewidth}r@{}}
\toprule
D1 classifier input & Components & Dimension \\
\midrule
Clip-global & Four block cosines and two difference statistics & 6 \\
Frame-centroid & Global (6) + five centroid-similarity summaries & 11 \\
Raw-patch composite & Global (6) + Hungarian (5) + centroid (2) + clip-nearest (3) & 16 \\
PartMetric fusion & Global (6) + the same ten local statistics after learned selection and projection & 16 \\
\midrule
Global + quadratic & Global (6) + elementwise squares (6) & 12 \\
No assignment & Global (6) + temporal nearest (5) + centroid (5) & 16 \\
\bottomrule
\end{tabular}
\end{table}

\subsection{Raw-Patch Composite}

The raw-patch composite tests whether retaining a grid of spatial tokens
helps without local annotations or a trainable projection. We freeze the visual encoder and
spatially pool each frame to an $8\times8$ grid of
$\ell_2$-normalized patch tokens $X_t=\{x_{t,i}\}_{i=1}^{64}$.  No mask,
part identity, or trainable local projection is used. For two paired
clips, the same eight normalized-time indices are sampled from each clip, and
cosine similarities at index $t$ form a $64\times64$ matrix $S_t$.
We compute
three complementary comparison components: five temporal summaries of
Hungarian scores, two temporal summaries of centroid similarity, and three
clip-level nearest-neighbour statistics. Their ten-dimensional concatenation
is the \emph{raw-patch composite}, using the same construction detailed below
for PartMetric but without projection or token selection. Single-score and
no-assignment variants support the factorial analysis.  A fold-local $L_2$-regularized logistic classifier uses
the global clip descriptor, the raw-patch composite, or both.

Compared with the frame-centroid input, the raw-patch composite changes
both the spatial representation and the statistics used to compare clips.

\subsection{Training-only Part Supervision}

After establishing the raw-patch composite, we add training-only part
localization and identity supervision to test whether learned local correspondence
provides value beyond preserving unlabeled local tokens. Masks and part
identities are used only for training; inference remains RGB-only.

\begin{figure*}[t]
  \centering
  \includegraphics[width=\textwidth]{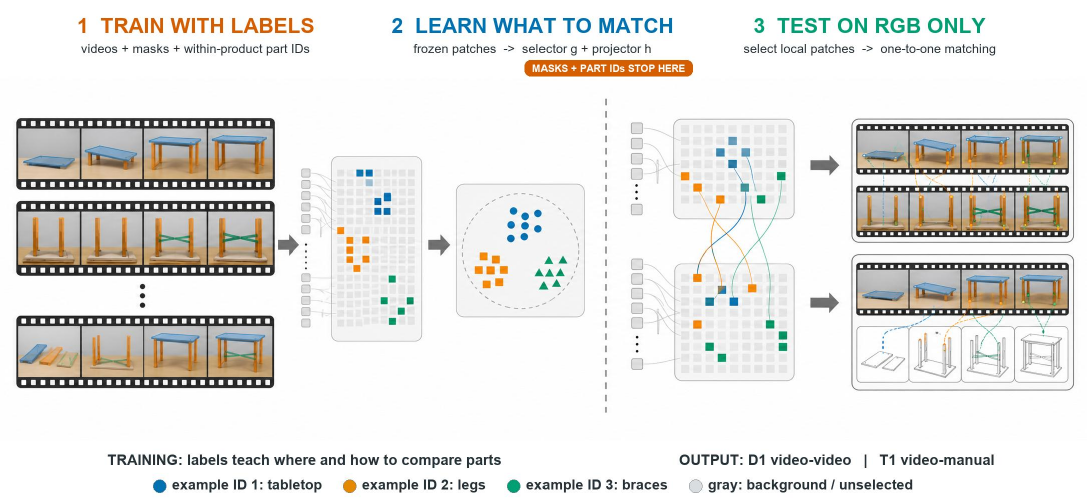}
  \caption{\textbf{PartMetric training and inference.} Training-only masks and part identities supervise local features; inference uses RGB patches only.}
  \label{fig:partmetric}
\end{figure*}

Figure~\ref{fig:partmetric} provides the corresponding visual summary.

We freeze the visual encoder and spatially pool its patch tokens to an $8\times8$ grid.
After the frame crop, each instance mask is mapped to the pooled grid with
nearest-neighbor resizing. Its feature is the mean of the tokens at the
covered grid cells $M$,
\begin{equation}
  v(M)=\frac{1}{|M|}\sum_{p\in M}x_p .
\end{equation}
A projector $h$ maps the frozen feature (1024-D for DINOv2-L) through
LayerNorm, a 256-D linear layer, GELU, and a 128-D linear layer. The
projected feature $z=h(v)/\|h(v)\|_2$ is normalized. For anchor $a$, a positive $p$ shares both
product and part-group identity, preferring a different video; a negative $n$
comes from a different part group of the same product. The metric loss is
\begin{equation}
 \mathcal{L}_{\mathrm{part}}=
 \left[s(z_a,z_n)-s(z_a,z_p)+0.2\right]_+,
 \label{eq:triplet}
\end{equation}
where $s$ is cosine similarity. Same-product negatives prevent coarse product
recognition from satisfying the objective.

Inference has no masks, so we jointly learn a foreground head
$g(x)=\mathrm{Linear}(\mathrm{LayerNorm}(x))$. The binary target marks grid
cells covered by resized instance masks. The foreground loss uses a
positive-class weight in binary cross-entropy (BCE). The total loss is
\begin{equation}
 \mathcal{L}=\mathcal{L}_{\mathrm{part}}+0.25\,
 \mathcal{L}_{\mathrm{BCE}}(g(x),\mathbb{1}[x\text{ is foreground}]).
 \label{eq:loss}
\end{equation}
During part supervision, only the projector and foreground head are trained.

\paragraph{Visual-only inference.}

For each test frame, we keep the 16 patches with largest $g(x)$. Given two
selected token sets $A$ and $B$, we project them with $h$ and solve
\begin{equation}
 \pi^*=\arg\max_{\pi}\sum_i s\!\left(h(A_i),h(B_{\pi(i)})\right)
 \label{eq:hungarian}
\end{equation}
with one-to-one Hungarian assignment. For D1, matching is performed at each
sampled time index.

\paragraph{Descriptor construction.}
We summarize the matched score using its temporal mean,
standard deviation, endpoints, and endpoint change (five values). Two values
summarize the temporal mean and deviation of selected-token centroid
similarity. Three clip-level values summarize bidirectional nearest-neighbour
similarity across all tokens: the mean from each direction and their joint
standard deviation. These ten values form the local descriptor. For the
variant without one-to-one assignment, we use five temporal summaries each for
selected-token symmetric-nearest and centroid similarity, preserving the
ten-dimensional input. Hungarian-only, nearest-only, and centroid-only
variants each use their corresponding five temporal summaries. The global
descriptor uses cosine and difference statistics of frozen encoder clip features.
A fold-local logistic classifier with $L_2=0.1$ uses global features,
local features, or their concatenation, which we call \emph{fusion}.

Concretely, Eq.~\ref{eq:hungarian} receives a $16\times16$ similarity matrix
and selects a set of pairs whose total similarity is maximal, with each token
used at most once. Unlike nearest-neighbour matching, five tokens cannot all
claim the same visually salient token. The algorithm has no trainable
parameters and does not change any similarity value. It can therefore enforce
exclusivity, but it cannot turn an appearance-driven matrix into an
identity-driven one; this is exactly what the matched ablations test.

For T1, the same visual-only procedure matches each sampled video frame to
each candidate manual diagram. A pairwise ranker fitted on non-held-out
products orders the candidates. The DINOv2 encoder stays frozen. Appendix~\ref{app:t1}
compares fixed PartMetric fusion with a residual video-to-manual adapter
trained with differentiable bidirectional soft matching.

\section{Experimental Methodology}

\label{sec:experiments}

\subsection{Datasets and Tasks}

We recovered 94 of the 97 public IMAW source videos. Exact-time
extraction yields 20,354 unique RGB images representing 20,435 annotation rows and 28,065 visible
part instances. The maximum timestamp quantization error is 0.017 seconds.
IKEA-Bench evaluation uses all 350 D1 and 320 T1 questions over 29 products.

We evaluate on two disjoint Assembly101 subsets. The first contains 30 toy
identities, 60 videos, 740 clips, and 700 balanced cross-view pairs. The
second was fixed before feature extraction and contains 38 previously unseen
toy identities, 76 videos, 760 clips, and 700 pairs. The three descriptors
that use no part annotations are evaluated on both full subsets. Official hand-box annotations are
available for 37 of the 38 toys in the second subset; PartMetric is therefore
evaluated on the corresponding 680 pairs. Both subsets follow the evaluation
and uncertainty protocol in Section~\ref{sec:evaluation-protocol}.

\subsection{Splits, Metrics, and Uncertainty}

\label{sec:evaluation-protocol}

\paragraph{Evaluation protocol.}
All learned IKEA-Bench configurations use the same product-disjoint
outer folds. The reported RGB evaluations of T1 use all 320 questions.

\paragraph{Statistical uncertainty.}
Full D1 claims use seeds 53, 54, and 55 and $20{,}000$ bootstrap replicates over seeds
and product clusters; deterministic descriptors are evaluated once.
For the 37-toy Assembly101 adaptation, a post-review analysis of the released
predictions independently resamples three training seeds and 37 toy clusters
with replacement in each of 20,000 replicates (bootstrap seed 20261001).
Each toy draw retains all its pairs and is shared by every sampled seed and
the deterministic baseline. We compute pair-weighted accuracy for each
sampled run, average its paired difference from the baseline, and report the
2.5th and 97.5th percentiles. This estimates the mean single-run improvement;
the probability-averaged ensemble and its toy-only interval remain separate.
No model is retrained for this uncertainty analysis. For T1,
\method{} reports mean $\pm$ population SD across seeds 53, 54, and 55, the soft adapter is
a seed-53 diagnostic, and no product-cluster interval is claimed.

\subsection{Matched Study Design}

We compare descriptors built without part annotations and PartMetric variants
that remove or replace learned components. Within each matched comparison,
the questions, outer folds, global features, and classifier family are shared.
Each descriptor receives a separately fitted classifier.

The primary contrasts compare complete classifier inputs under a fixed
evaluation protocol and classifier family. Successive contrasts measure the
gain from adding patch-derived frame-similarity statistics, changing to a
raw-patch composite, and adding a learned foreground selector and part-identity
metric. Token sources, summary statistics, and input dimensions are not all
held constant, so these contrasts are not pure causal effects of pooling timing.

The comparisons in Table~\ref{tab:temporal-controls} use this protocol to
examine the role of the similarity summaries, token source, frame pairing,
and matching rule in the observed centroid gain.

We then test whether the residual differences can be explained by a particular
matching rule, the amount of privileged annotation, or the frozen
representation itself. For the first question, both unprojected and privileged features
are evaluated with Hungarian-only, symmetric-nearest-only, centroid-only, and a
no-assignment nearest-plus-centroid composite. For the second, PartMetric is
trained on deterministic 10\%, 25\%, 50\%, and 100\% subsets of the privileged
frames inside each outer fold, with identical D1 pair labels and evaluation
questions. For the third, we repeat the protocol with frozen DINOv2-B and
matched CLIP extractions \citep{radford2021clip} in place of DINOv2-L. The DINO models share the
$8\times8$ grid; CLIP-B/32 uses its native projected $7\times7$ grid, while
CLIP-L/14@336 is evaluated at a pre-specified $12\times12$ pooled grid from its
native $24\times24$ tokens.

For interpretation we treat the core decompositions as
\begin{align}
  \Delta_{\text{frame-stats}} &= \text{FrameCentroid} - \text{ClipGlobal},\\
  \Delta_{\text{local-set}} &= \text{raw-patch composite} - \text{frame centroid},\\
  \Delta_{\text{privileged}} &= \text{PartMetric} - \text{raw-patch composite}.
\end{align}
These are differences in accuracy between fitted descriptors, not an additive
causal decomposition. They share the classifier family and task protocol;
Table~\ref{tab:descriptor-dimensions} specifies their different inputs.

Learned comparisons are repeated for seeds 53, 54, and 55. The raw-patch
variants are deterministic given the cached features. Their uncertainty is
computed by resampling product clusters.
The label-fraction seed controls both initialization and subset selection.  We
report means and population SDs across seeds 53, 54, and 55 for complete learned runs.
Pairwise contrasts resample both seeds (where applicable) and product clusters.
Appendix~\ref{app:controls} reports state distillation, temporal modelling,
mask-affinity learning, and frozen mask features.

The PartMetric variants and hyperparameters
were locked before seeds 54 and 55.  The factorial for the raw-patch composite was added after
inspecting seed 53 specifically to challenge the emerging identity-supervision
explanation; it was then evaluated without tuning on the full fixed ledger and
repeated with DINOv2-B.  We therefore treat it as a strong diagnostic and make
its post-hoc status explicit rather than presenting it as confirmatory
evidence. The external replication instead tests the revised explanation on
disjoint toys.

\paragraph{External replication protocol.}
Assembly101 provides synchronized multi-view procedural videos and coarse action
segments \citep{sener2022assembly101}. Before inspecting outcomes, we fix 30
toys, one sequence and two synchronized RGB views per toy, yielding 60 source
videos and 740 clips. We sample eight frames from the interior between 20\% and 80\% of each
eligible coarse segment and form 700 balanced pairs. Positives use the same
coarse segment across views; hard negatives use adjacent segments from the same
sequence and toy. Frozen DINOv2-L tokens, fold-local logistic regression, five
toy-disjoint folds, and toy-cluster resampling match the main protocol. This
constructed task is not an official Assembly101 benchmark or split.

For an independent confirmation, we exclude all 30 initial toys and freeze a
second manifest before feature extraction or outcome inspection. Deterministic
selection by required video bytes yields 38 new toys, 76 videos, 760 clips, and
700 balanced pairs under the same sampling, folding, classifier, and bootstrap
protocol. This tests subset dependence without tuning the descriptors
to the initial external result.

Because Assembly101 lacks pixel-level part masks, \emph{PartMetric-A101} uses
training-only 2D hand boxes for localization and active-object nouns for
identity. Held-out toys are excluded from metric training and inference remains
RGB-only. The initial supervision covers 5,306 of 5,920 sampled frames and 71
nouns. In the confirmation, one frozen sequence lacks an official hand-box file;
before PartMetric training, an outcome-blind availability rule therefore fixes a
37-toy, 680-pair balanced supervised subset, with 4,925 privileged frames and 68
nouns. We treat both as adaptations, not annotation-equivalent IKEA replications.

Zero-shot VLM results from IKEA-Bench are reported only as a separate resource
condition. Our task heads and part metric train on non-held-out products,
whereas the VLMs answer zero-shot. We therefore make no state-of-the-art or
leaderboard claim from a cross-condition numerical comparison.

\subsection{Implementation and Resources}

For all main ablations, we cache frozen patch features per backbone and reuse
them for matching and downstream heads. We evaluate DINOv2-L, DINOv2-B,
CLIP-B/32, and the pinned official CLIP-L/14@336 checkpoint. The high-resolution
configuration uses projected last-layer patch tokens at their native $24\times24$
resolution, pooled to $12\times12$ before the fixed comparison code; its model,
token definition, and pooling grid were fixed before execution.

The metric trains for six epochs with AdamW, learning rate $5\times10^{-4}$,
weight decay $10^{-3}$, triplet batches of 512, foreground batches of at most
64 frames, and gradient norm clipped at 2.0. All hyperparameters were locked
before seeds 54 and 55 were run. Training and inference use only public
benchmark/source assets; no benchmark answer from a held-out product enters metric
or classifier fitting.

\paragraph{Resource conditions.}
The clip-global, frame-centroid, and raw-patch classifiers use task labels
and require no part annotations. \method{} also uses masks and within-product
part identities during training, with RGB-only inference. Zero-shot VLMs
and structured test-time baselines use different resources and are reported
separately.
Table~\ref{tab:representation-guide} summarizes the four descriptors.

\section{Results and Analysis}

\label{sec:results}

\subsection{RQ1: Do patch-derived frame-similarity statistics help?}
\label{sec:rq1}

\paragraph{Frame-centroid statistics improve downstream D1 accuracy.}
With DINOv2-L frozen, the D1 classifier fitted to the six clip-global
features reaches 58.29\% accuracy. A separately fitted classifier given
five additional frame-centroid similarity statistics reaches 64.57\%
(Table~\ref{tab:ladder}). The corresponding accuracies with DINOv2-B frozen
are 59.43\% and 65.14\%. The centroid gains are 6.29 of 8.57 points on L and
5.71 of 6.57 points on B, or approximately 73\% and 87\% using unrounded
accuracies. The ratios are descriptive and have no reported uncertainty
intervals. The paired accuracy contrasts below quantify uncertainty about
the gains. The raw-patch composite scores 2.29 points higher than the
frame-centroid descriptor on L and 0.86 points higher on B.

Both classifiers use the same sampled frames, frozen encoder, folds, and
classifier family. The augmented input uses five frame-centroid statistics
without learning a local metric or assigning individual patches.

\paragraph{Paired uncertainty and alternative classifier inputs.}
For DINOv2-L, frame-centroid minus clip-global is $+6.29\pp$ with a 95\%
product-cluster bootstrap CI of $[2.22,10.54]\pp$. The Holm-adjusted
$p$-value is $0.012$ across the three primary descriptor contrasts and
$0.032$ across the broader family of nine comparisons.
Table~\ref{tab:temporal-controls} shows that expanding the global input
with squares reaches 59.71\%, and computing the same summaries from
frame-global tokens reaches 60.29\%. The original and reversed centroid
pairings both reach 64.57\% with DINOv2-L frozen. The observed gain can
therefore survive this change in frame pairing.

\paragraph{Interpretation and boundary.}
Together, these comparisons show that patch-derived frame-similarity
statistics provide predictive information beyond the chosen global descriptor
in the studied frozen-DINOv2 protocols. They do not determine whether the gain
comes from token source, nonlinear similarity summaries, pooling timing, or an
interaction among them. The raw-patch-minus-centroid interval on L is
$[-1.27,5.67]\pp$, so the point-estimate ordering does not establish a
positive residual effect. RQ2 tests the empirical scope of this finding.

\par\smallskip
\noindent\fcolorbox{gray!45}{gray!8}{%
\parbox{\dimexpr\linewidth-2\fboxsep-2\fboxrule\relax}{%
\small\textbf{Key Takeaway (RQ1).} Across DINOv2-B/L, adding patch-derived frame-similarity statistics gives the majority of the global-to-composite point-estimate improvement. This is a descriptor comparison, not an isolated pooling effect.}}
\par\smallskip

\subsection{Where does the frame-centroid gain transfer? (RQ2)}

\paragraph{Assembly101 replication.}
The initial 30-toy subset preserves the DINOv2-L ordering:
71.71\% clip-global, 75.29\% frame centroid, and 76.43\% for the raw-patch composite.
The raw-patch composite minus clip-global is $+4.71\pp$ (95\% CI $[1.66,7.98]\pp$,
$p=0.0014$), and PartMetric-A101 averages $80.33\pm0.13$\%.
Appendix Table~\ref{tab:assembly101-contrasts} gives the paired contrasts.
The outcome-blind 38-toy confirmation in Table~\ref{tab:ladder} again
orders clip-global, frame centroid, and the raw-patch composite at 75.43\%, 77.43\%, and 77.71\%;
the centroid-minus-global interval crosses zero
($+2.00\pp$, $[-0.59,4.73]\pp$, $p=0.1532$). Thus the positive point-estimate
ordering recurs, but the confirmation contrast remains uncertain.

\begin{figure*}[!htbp]
  \centering
  \includegraphics[width=\textwidth]{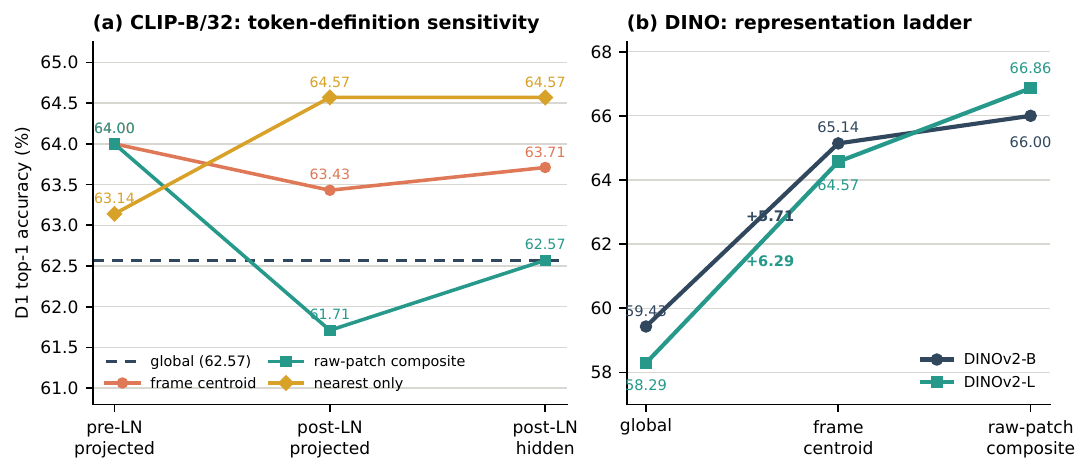}
  \caption{\textbf{Backbone and token-definition sensitivity.} Frame-centroid features improve downstream D1 accuracy with both frozen DINOv2 encoders. The CLIP comparisons leave the gain uncertain.}
  \label{fig:backbone-ladder}
\end{figure*}

\paragraph{Backbone transfer.}
Figure~\ref{fig:backbone-ladder} shows the downstream D1 gain with either
frozen DINOv2 encoder. CLIP image encoders are applied independently to
every sampled frame and provide a cross-family boundary rather than a third
confirmation. CLIP-B/32 gains are small and token-definition sensitive. In the
pre-specified CLIP-L/14@336 configuration, global and frame-centroid accuracy are
63.43\% and 65.43\%: $+2.00\pp$ with 95\% product-cluster CI
$[-0.49,4.58]\pp$ ($p=0.1438$). The raw-patch composite reaches 63.71\%, $1.71\pp$
below centroid with an interval crossing zero. Appendix
Table~\ref{tab:clip-token-sensitivity} gives the high-resolution results
and the token definitions.

\FloatBarrier

\paragraph{The gain remains uncertain with high-resolution CLIP.}
The CLIP-L/14@336 comparison gives a positive point estimate with a
confidence interval that crosses zero. The CLIP and DINOv2 encoders also
differ in pretraining, normalization, and patch geometry. These comparisons
leave the contributions of those factors unresolved.

\begin{figure}[!htb]
  \centering
  \includegraphics[width=0.8\linewidth]{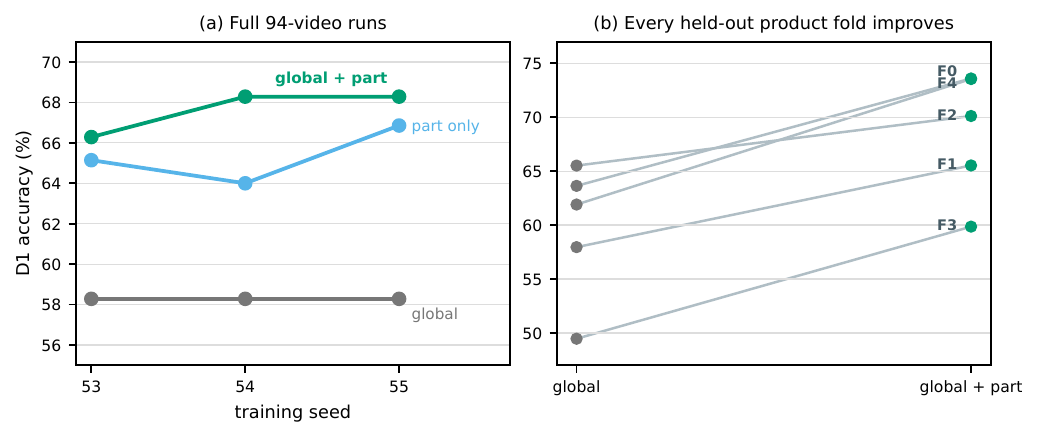}
  \caption{\textbf{PartMetric stability on D1.} Fusion exceeds clip-global in each seed overall and in each held-out fold pooled across seeds.}
  \label{fig:stability}
\end{figure}

Figure~\ref{fig:stability} and Appendix Table~\ref{tab:seedappendix} show that
PartMetric fusion outperforms clip-global on D1 in each seed overall and
in each held-out fold pooled across seeds.

\paragraph{Transition concentration.}
We hypothesized in advance that the frame-centroid gain would be larger for
spatially concentrated changes. On 330 eligible adjacent-state pairs,
concentration is measured as the top-10\%-cell share of patch change energy.
The gain over clip-global accuracy decreases by $7.60\pp$ per concentration SD
(95\% CI $[-13.70,-2.67]\pp$, $p=0.0007$).
Table~\ref{tab:assembly101-concentration} shows the gain by concentration quartile.

\begin{figure}[!htb]
  \centering
  \includegraphics[width=0.8\textwidth]{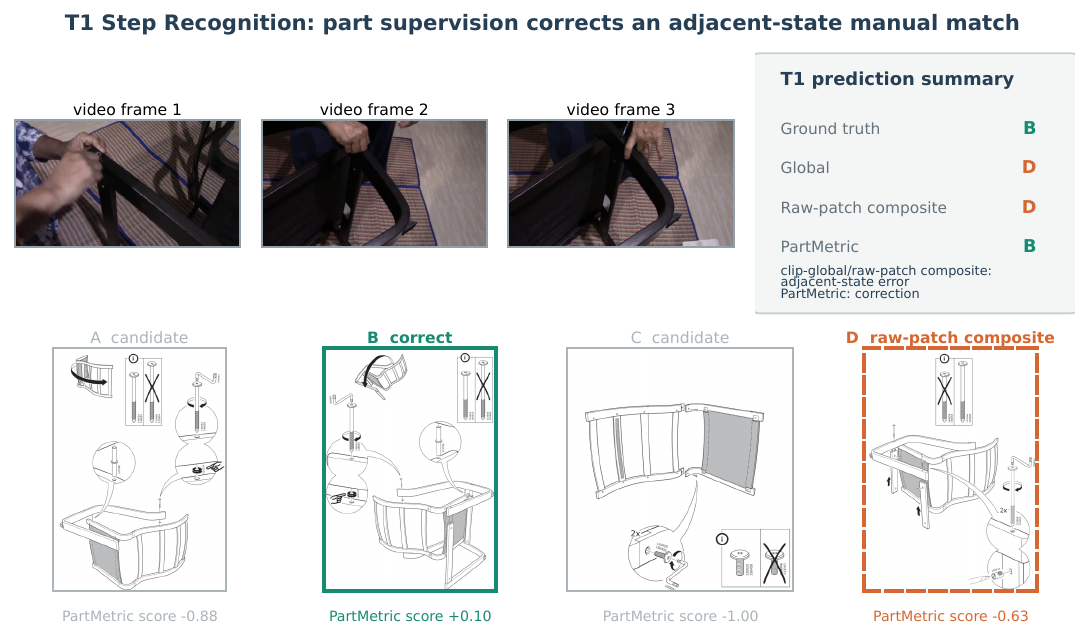}
  \caption{\textbf{T1 cross-depiction example.} PartMetric corrects one adjacent-state manual match missed by the clip-global baseline and raw-patch composite.}
  \label{fig:t1-qualitative}
\end{figure}

\paragraph{Cross-depiction transfer.}
On 320 T1 questions (Table~\ref{tab:ladder}), clip-global scores 44.69\%,
frame centroid 45.94\%, the raw-patch composite 45.00\%, and PartMetric
$49.17\pm0.97$\%. \mbox{Appendix Table~\ref{tab:t1appendix} gives the per-seed results.}
Figure~\ref{fig:t1-qualitative} illustrates one corrected adjacent-state error,
but the aggregate result remains below 50\%.

\noindent\fcolorbox{gray!45}{gray!8}{%
\parbox{\dimexpr\linewidth-2\fboxsep-2\fboxrule\relax}{%
\small\textbf{Key Takeaway (RQ2).} Frame-centroid classifiers score higher on both Assembly101 subsets, with an uncertain gain on the independent subset. The CLIP and T1 results leave broader transfer uncertain.}}
\par\smallskip

\subsection{RQ3: When do the raw-patch composite and learned local correspondence add value beyond frame centroids?}
\label{sec:rq3}

\paragraph{The raw-patch composite adds a smaller, backbone-dependent increment.}

Relative to frame centroid, the raw-patch composite adds $2.29\pp$ on
DINOv2-L and $0.86\pp$ on DINOv2-B. The direct interval on L crosses zero.
In Appendix Table~\ref{tab:rawfactorial}, Hungarian matching gives the highest
point estimate on L, nearest neighbours give the highest on B, and the
variant without one-to-one assignment remains competitive.

In the D1 comparisons, explicit patch-level comparison provides a smaller
point-estimate increment whose value depends on the descriptor and backbone.
Occlusion, viewpoint, and scale may affect which patches are mutually visible.
Frame-centroid statistics avoid committing to patch assignments while still
improving over the chosen global baseline; this does not establish that they
retain all useful local information.

\paragraph{The gain from training-only part supervision varies by protocol.}

On the fixed 37-toy, 680-pair annotation-eligible Assembly101
subset, the matched raw-patch composite scores 77.21\%. PartMetric-A101 averages
$82.40\pm1.01$\% across seeds, a $+5.20\pp$ run-mean gain with a paired
95\% seed/toy-cluster bootstrap interval of $[2.49,8.28]\pp$ (20,000
replicates). This is our primary supervised result. The fixed three-seed
ensemble reaches 83.82\%; its
secondary paired contrast is $+6.62\pp$ (95\% CI $[3.92,9.29]\pp$,
$p<0.0001$).

On IKEA-Bench D1-L, the corresponding run-mean gain is $+0.76\pp$ with
interval $[-2.72,4.09]\pp$, which does not establish a positive effect.

The gain over raw patches is larger for the Assembly101 adaptation using
hand boxes and active-object labels than for the IKEA-Bench experiment using
instance masks and within-product identities. Dataset properties and
annotation semantics differ together, leaving the source of this gap unresolved.

\begin{figure}[!htbp]
  \centering
  \includegraphics[width=0.7\textwidth]{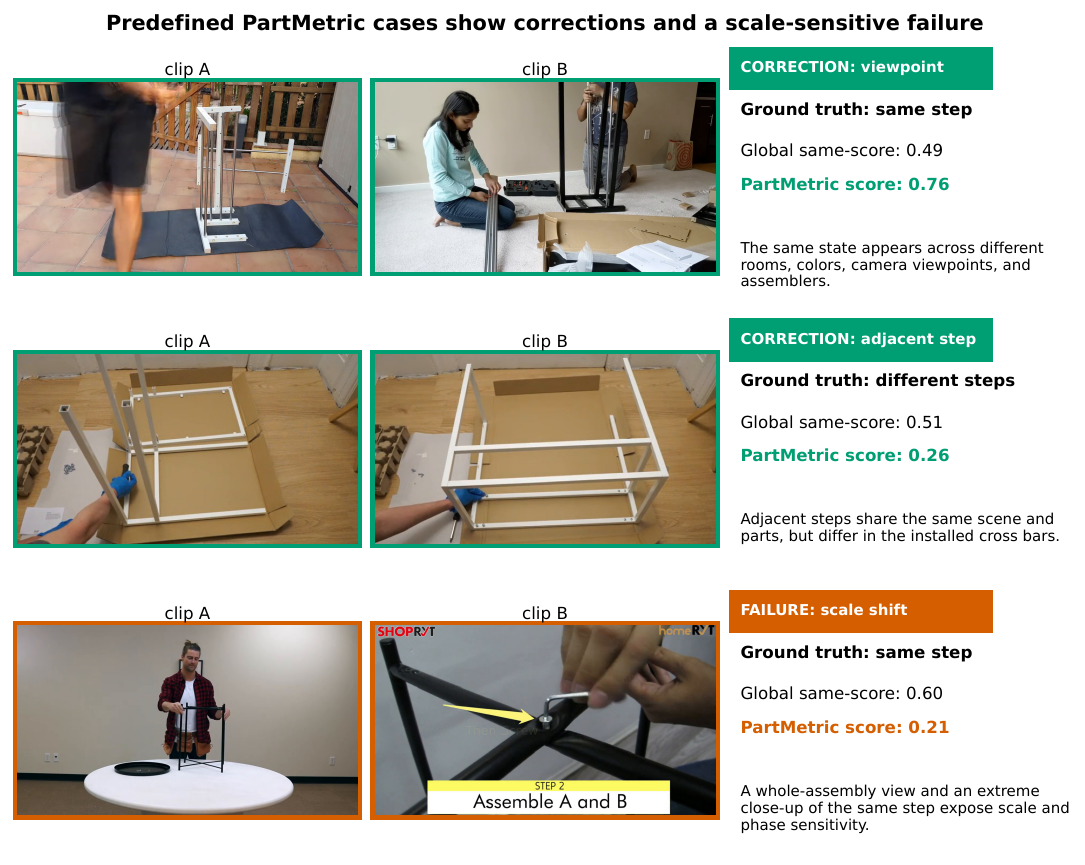}
  \caption{\textbf{PartMetric successes and failure on D1.} Two predefined
  clip-global errors are corrected and one scale-sensitive regression remains;
  scores are probabilities of the ``same step'' label.}
  \label{fig:qualitative}
\end{figure}

Figure~\ref{fig:qualitative} shows three predefined cases. PartMetric corrects
two clip-global errors near the decision threshold and introduces an error
in the case with an extreme scale shift. Because the examples
were selected against clip-global rather than the raw-patch composite, they
illustrate behavior and failure modes rather than the marginal supervised gain.

\paragraph{Annotation efficiency and backbone dependence.}

\begin{figure}[t]
  \centering
  \includegraphics[width=\linewidth]{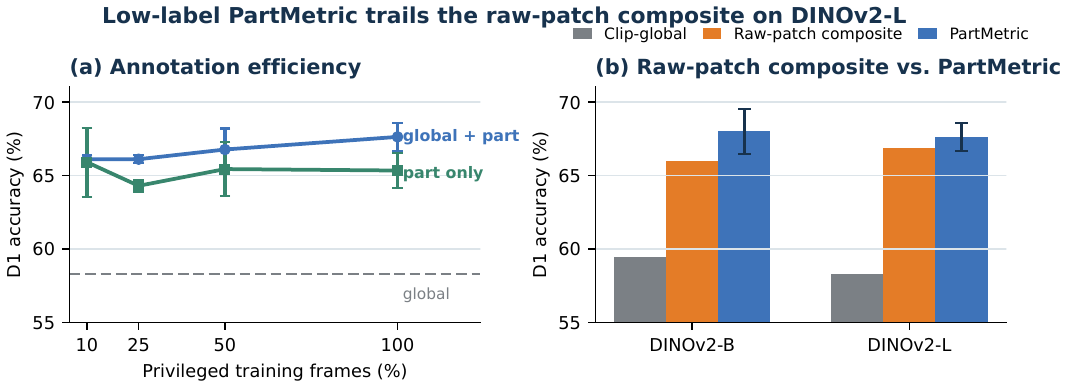}
  \caption{\textbf{Label fractions and the raw-patch composite on D1.} Low-label
  PartMetric approaches full-coverage accuracy but does not exceed the
  raw-patch composite.}
  \label{fig:efficiency}
\end{figure}

Figure~\ref{fig:efficiency} compares annotation coverage and the two DINOv2 backbones.  With DINOv2-L, 10\% and
25\% of privileged frames both reach $66.10\pm0.27$\% fusion accuracy; 50\%
reaches $66.76\pm1.43$\%, and 100\% reaches $67.62\pm0.94$\%.  Thus the first
10\% approaches the full-coverage PartMetric score, but the 10\% and 25\%
variants do not exceed the 66.86\% raw-patch composite. Full coverage adds 1.52
points over 10\%. The fractions are not strictly monotonic across individual
seeds, so these data do not establish a calibrated annotation-cost curve or a
low-label advantage over the raw-patch composite.

With DINOv2-B frozen, the PartMetric classifier averages $68.00\pm1.53$\%
accuracy, compared with 59.43\% for clip-global and 66.00\% for the raw-patch
composite. The gain over raw patches is 2.00 points on B and 0.76 points on L.
Both gains are smaller than the increase from adding frame-centroid features.

Appendix Table~\ref{tab:diagnosticappendix} reports the matched L factorial. With
all tokens, the learned metric
reaches $66.67\pm0.36$\%, versus 66.86\% for the raw-patch composite: a $-0.19$-point
contrast with interval $[-3.96,3.80]$ ($p=0.939$).  Under the predicted
foreground, learned versus unprojected tokens is +2.29 points, but its interval
$[-2.23,6.35]$ also crosses zero ($p=0.313$). Applying predicted foreground
filtering reduces the raw-patch composite from
66.86\% to $65.33\pm0.49$\%. These comparisons leave the separate
contributions of metric learning and token selection uncertain.

Appendix Table~\ref{tab:controlappendix} compares alternative uses of
the frozen features and training annotations. Global state distillation
reaches 44.57\%, a local-slot temporal student 56.57\%, generic mask-affinity
training 54.29\%, and frozen mask-feature fusion 58.00\%. All score below
the raw-patch composite. This makes direct comparison of frozen patch
sets a relevant reference for evaluating learned local features.

\par\smallskip
\noindent\fcolorbox{gray!45}{gray!8}{%
\parbox{\dimexpr\linewidth-2\fboxsep-2\fboxrule\relax}{%
\small\textbf{Key Takeaway (RQ3).} PartMetric's gain over raw patches is uncertain on IKEA-Bench. On the annotation-eligible Assembly101 subset, it improves accuracy by 5.20 points on average across training seeds.}}
\par\smallskip

\section{Discussion}

\label{sec:discussion}

Adding patch-derived frame similarities improves D1 accuracy with both
frozen DINOv2 encoders. The frame-centroid classifier also scores higher than
the clip-global classifier on both Assembly101 subsets, with an uncertain gain
on the independent subset. The benefit of learned local features over raw patches
depends on the protocol. The CLIP and T1 results leave broader transfer unresolved.

The pattern is consistent with useful state information in frozen DINOv2
patch-derived summaries beyond the global descriptor. It does not isolate the
effect of pooling timing, and it does not identify why
CLIP behaves differently: pretraining objective, normalization, token
definition, and exposed spatial resolution vary together. T1 further shows
that preserving evidence within video does not by itself solve alignment
between photographic frames and manual diagrams.

The choice of baseline shapes what a supervised gain means. A comparison
with clip-global features includes the benefit of access to spatial
evidence. The raw-patch reference measures what learned local features add
once patch information is already available. This distinction explains why
PartMetric's gain over clip-global features on IKEA-Bench can coexist with
an uncertain gain over raw patches.

\section{Limitations and Responsible Use}
\label{sec:limitations}

Our conclusions are scoped to IKEA-Bench D1/T1, two non-overlapping Assembly101
subsets, sampled frames, and frozen DINO/CLIP encoders. Product- or
\texttt{toy\_id}-clustered inference and held-out folds address dependence and
leakage, but larger datasets and video-native backbones are needed for broad
generalization. We focus on frozen image encoders because the assembly-guidance
setting pairs sampled video frames with static manual diagrams, and a common
image encoder lets us audit both input types while reusing the same cached
features. This is an experimental scope choice, not evidence that temporal
pretraining is unnecessary; no video-native encoder is evaluated here.
The Assembly101 tasks are constructed evaluations rather than
official benchmark splits, and the D1 factorial for the raw-patch composite is a post-hoc diagnostic.
Three of 97 public IMAW source videos could not be recovered. Assembly101 hand
boxes and active-object identities are not
annotation-equivalent to IKEA masks and part identities, so their supervision
gains should not be treated as a controlled dataset comparison. The 37-toy,
680-pair PartMetric subset reflects missing official hand boxes and is therefore
compared with its matched raw-patch composite. PartMetric is trained on mask-averaged
instance features but applies the learned projection to individual pooled tokens
at inference; this train--test granularity mismatch may limit how faithfully
identity supervision transfers. The new Assembly101 run-mean interval is
conditional on the three observed seeds and 37 toy clusters. It captures their
resampling variability, not the uncertainty of retraining on a newly sampled
dataset or changing the training protocol.

The method is not a general assembly-understanding system: CLIP transfer remains
unresolved, highly concentrated state changes remain difficult, and T1
video-to-manual accuracy remains below 50\%. These boundaries motivate
higher-resolution or video-native features and stronger cross-depiction
alignment. The system should not be used for safety-critical assembly
verification without task-specific validation.

\section{Conclusion}
We compared representation and similarity descriptors for cross-view
assembly-state matching with frozen image encoders. With DINOv2-L frozen,
the D1 classifier reaches 64.57\% with added frame-centroid statistics,
versus 58.29\% with clip-global features and 66.86\% with the raw-patch composite.
The frame-centroid variant thus yields the majority of the point-estimate
improvement; DINOv2-B shows the same descriptive pattern. These comparisons
establish the usefulness of the augmented descriptor in the studied settings,
not an isolated effect of aggregation timing or a general pooling principle.
Training-only PartMetric adds a $+5.20\pp$ run-mean gain on the
annotation-eligible Assembly101 subset (95\% seed/toy-cluster CI
$[2.49,8.28]\pp$), whereas its $+0.76\pp$ gain over the IKEA-Bench raw-patch
composite is uncertain. The global-to-centroid contrast also remains uncertain
on the outcome-blind Assembly101 confirmation, and CLIP and video-to-manual
T1 do not reproduce the DINOv2 pattern reliably. The contribution is a
controlled descriptor comparison and evaluation protocol with explicit
empirical boundaries.

\bibliography{references}
\bibliographystyle{tmlr}

\appendix

\section{Detailed data and leakage protocol}
\label{app:protocol}

\paragraph{Evaluation tasks.}
D1 Cross-View Matching contains 350 balanced binary questions. Each question
provides two pre-segmented clips from the same product and asks whether they
depict the same step. T1 Step Recognition pairs a clip with candidate manual
diagrams. Of the 320 T1 questions, 71 have three candidates and 249 have four.
The reported RGB comparisons use every released question on both tasks.

\paragraph{Privileged source coverage.}
The source expects 97 public IMAW videos. We recovered 94. Exact-time extraction
produced 20,354 unique RGB images from 20,435 annotated frame rows and 28,065 visible
part instances. Every available video was extracted successfully, cached-image
counts matched feature counts, and the maximum timestamp quantization error was
0.017 seconds. Missing source videos affect privileged training coverage, not
the released D1 or T1 evaluation questions.

\paragraph{Five product-disjoint outer folds.}
Products are assigned deterministically to one of five folds. For outer fold
$k$, the metric, foreground head, D1 classifier, and T1 ranker are fitted using
only products outside $k$. All RGB frames, masks, part strings, and benchmark
training questions associated with held-out products are removed before any
optimization. Part strings are canonical only within a product; no string is
treated as a universal semantic class. Test-time inputs are RGB clips for D1
and RGB clips plus unmasked candidate diagrams for T1.

\paragraph{Model selection.}
We used seed 53 for development and then froze the hyperparameters reported
in Appendix~\ref{app:optimization}. Learned factorial variants and annotation
fractions were declared before the three-seed runs. The raw-patch composite
factorial was added post hoc after seed 53 and run untuned; no variant was
selected by test accuracy. We report every set rule on both backbones.

\section{Architecture and optimization details}
\label{app:optimization}

\paragraph{Frozen representation.}
DINOv2-L supplies 1024-D patch tokens and is never fine-tuned. Tokens are
pooled to an $8\times8$ grid. For each instance, we average the tokens in
its resized mask. The projector applies LayerNorm, a 256-D linear layer,
GELU, and a 128-D linear layer, followed by $\ell_2$ normalization. The
foreground head is LayerNorm followed by a scalar linear layer. DINOv2-B uses
the same heads and protocol with its 768-D input width. The trainable metric
and foreground heads contain 300,417 parameters for DINOv2-L and 233,601 for
DINOv2-B; the backbone remains frozen.

\paragraph{Triplets and foreground supervision.}
An anchor and positive share product and part-group string, with a different
source video preferred whenever available. A negative is a different part
group from the same product. This prevents product appearance alone from
satisfying the objective. We optimize cosine triplet loss with margin 0.2 plus
$0.25$ times foreground binary cross entropy. Foreground class weight is
computed per batch and clipped to $[1,10]$.

\paragraph{Optimization.}
Each fold trains for six epochs with AdamW, learning rate $5\times10^{-4}$,
weight decay $10^{-3}$, triplet batch size 512, and at most 64 foreground
frames per update. Gradients are clipped to norm 2.0. The principal runs use
Python 3.10, PyTorch 2.5.1, NumPy 1.26.4, and SciPy 1.15.3 on one NVIDIA RTX
A6000 per process.

\paragraph{Downstream models.}
At inference, the 16 tokens with highest predicted foreground score are kept
per frame. Hungarian assignment maximizes cosine similarity in projected
space. Temporal summary statistics form the local descriptor described in
Section~\ref{sec:method}. The global descriptor is fixed across every matched
comparison. Fold-local logistic regression uses $L_2=0.1$ and either global,
local, or concatenated features. The second-backbone experiment changes only
the frozen DINOv2 width and its corresponding feature caches.

\section{Stability and paired uncertainty}
\label{app:full}

Table~\ref{tab:seedappendix} reports the seed- or fold-level stability results.

\begin{table}[!htbp]
\centering
\footnotesize
\caption{\textbf{D1 stability by seed and held-out fold (accuracy, \%).}
Bold marks the higher displayed accuracy within each seed or fold; PartMetric
fusion uses additional training-only supervision.}
\label{tab:seedappendix}
\begin{minipage}[t]{0.48\linewidth}
\centering
\textbf{(a) Across training seeds}\\[2pt]
\setlength{\tabcolsep}{3.5pt}
\begin{tabular}{@{}lrrrr@{}}
\toprule
Seed & Global & Part & Fusion & Gain \\
\midrule
53 & 58.29 & 65.14 & \textbf{66.29} & +8.00 \\
54 & 58.29 & 64.00 & \textbf{68.29} & +10.00 \\
55 & 58.29 & 66.86 & \textbf{68.29} & +10.00 \\
\midrule
Mean & 58.29 & 65.33 & \textbf{67.62} & +9.33 \\
Population SD & 0.00 & 1.17 & 0.94 & 0.94 \\
\bottomrule
\end{tabular}
\end{minipage}\hfill
\begin{minipage}[t]{0.47\linewidth}
\centering
\textbf{(b) Across held-out folds}\\[2pt]
\setlength{\tabcolsep}{4pt}
\begin{tabular}{@{}lrrr@{}}
\toprule
Held-out fold & Gain & Global & Fusion \\
\midrule
0 & +9.96 & 63.64 & \textbf{73.59} \\
1 & +7.58 & 57.95 & \textbf{65.53} \\
2 & +4.60 & 65.52 & \textbf{70.11} \\
3 & +10.39 & 49.46 & \textbf{59.86} \\
4 & +11.64 & 61.90 & \textbf{73.54} \\
\bottomrule
\end{tabular}
\end{minipage}
\end{table}

All seeds and held-out folds show positive fusion gains. The fold panel pools
the three seeds, so unequal fold sizes make its unweighted mean unsuitable as
the headline result. These gains are relative to clip-global, not the stronger
raw-patch composite.

\setcounter{topnumber}{5}
\setcounter{bottomnumber}{3}
\setcounter{totalnumber}{8}
\renewcommand{\topfraction}{0.95}
\renewcommand{\bottomfraction}{0.90}
\renewcommand{\textfraction}{0.05}
\renewcommand{\floatpagefraction}{0.70}
\setlength{\floatsep}{8pt plus 2pt minus 2pt}
\setlength{\textfloatsep}{9pt plus 2pt minus 2pt}
\setlength{\intextsep}{9pt plus 2pt minus 2pt}
\paragraph{Paired uncertainty.}
Across 20,000 bootstrap replicates resampling the three seeds and 29 product
clusters, fusion improves over clip-global by $9.33\pp$ with a 95\% interval
of $[4.13,14.63]\pp$. This interval reflects variability across the observed
products and seeds.

\section{Complete intervention details}
\label{app:tmlraudit}

Table~\ref{tab:diagnosticappendix} compares token selection and local
matching variants with DINOv2-L frozen.

\begin{table}[!htbp]
\centering
\small
\setlength{\tabcolsep}{6pt}
\setlength{\belowcaptionskip}{\abovecaptionskip}
\setlength{\abovecaptionskip}{0pt}
\caption{\textbf{DINOv2-L descriptor decomposition (accuracy, \%).}
Bold marks the highest displayed accuracy in each column within the learned
composites and, separately, the other learned matching variants.}
\label{tab:diagnosticappendix}
\begin{tabular}{lrr}
\toprule
DINOv2-L descriptor & Part only & Global + part \\
\midrule
Raw-patch composite, all tokens & 64.57 & 66.86 \\
Raw-patch composite, predicted foreground & $63.81\pm 0.36$ & $65.33\pm 0.49$ \\
Learned, all tokens, composite & $\mathbf{65.33\pm 0.94}$ & $66.67\pm 0.36$ \\
Learned, predicted foreground, composite & $\mathbf{65.33\pm 1.17}$ & $\mathbf{67.62\pm 0.94}$ \\
\midrule
Learned, Hungarian only & $47.24\pm 1.17$ & $56.10\pm 0.75$ \\
Learned, nearest only & $46.86\pm 0.47$ & $\mathbf{58.19\pm 1.05}$ \\
Learned, centroid only & $44.86\pm 2.44$ & $57.05\pm 2.12$ \\
Learned, no assignment & $\mathbf{48.38\pm 1.55}$ & $57.52\pm 1.89$ \\
\bottomrule
\end{tabular}
\end{table}

The learned composite is much stronger than any learned single-rule descriptor.
Replacing it with the matched no-assignment construction loses 10.10 points, with
a paired interval of $[5.71,14.55]$. With raw patches, the Hungarian-only
variant exceeds the nearest-plus-centroid variant without one-to-one
assignment by 1.71 points, with interval $[-1.25,4.97]$.

\paragraph{Annotation and backbone checks.}
Using 10\%, 25\%, or 50\% of privileged frames gives DINOv2-L fusion accuracy between
$66.10\pm 0.27$\% and $66.76\pm 1.43$\%, compared with $67.62\pm 0.94$\% at full
coverage; the small sample does not support a monotonic annotation-efficiency
claim. On DINOv2-B, privileged fusion averages $68.00\pm 1.53$\% across seeds
against a 59.43\% global baseline. Its raw-patch composite reaches 66.00\%;
nearest-only, its best isolated rule, reaches 67.43\%.

The ablation implementation reproduces every original learned-current probability
for seeds 53, 54, and 55 (maximum absolute discrepancy 0), confirming consistency
between the headline and factorial results. The public artifact release
provides per-question probabilities in the prediction ledgers, and source
hashes and bootstrap seeds in the audit summaries.

\FloatBarrier

\section{Representation sensitivity and external statistics}
\label{app:representation-controls}

Table~\ref{tab:clip-token-sensitivity} compares the frozen CLIP inputs
used to test transfer of the frame-centroid gain.

\begin{table}[!htbp]
\centering
\small
\setlength{\tabcolsep}{5pt}
\setlength{\belowcaptionskip}{\abovecaptionskip}
\setlength{\abovecaptionskip}{0pt}
\caption{\textbf{CLIP token-definition comparisons on D1 (accuracy, \%).} Bold
marks the best within each row; the final row is the pre-specified
CLIP-L/14@336 configuration.}
\label{tab:clip-token-sensitivity}
\begin{tabular}{lrrrr}
\toprule
CLIP model and patch definition & Global & Centroid & Composite & Nearest \\
\midrule
Pre-LN projected & 62.57 & \textbf{64.00} & \textbf{64.00} & 63.14 \\
Post-LN projected & 62.57 & 63.43 & 61.71 & \textbf{64.57} \\
Post-LN hidden & 62.57 & 63.71 & 62.57 & \textbf{64.57} \\
L/14@336, projected, $12\times12$ & 63.43 & \textbf{65.43} & 63.71 & 63.14 \\
\bottomrule
\end{tabular}
\end{table}

\begin{table}[!htbp]
\centering
\small
\setlength{\tabcolsep}{7pt}
\setlength{\belowcaptionskip}{\abovecaptionskip}
\setlength{\abovecaptionskip}{0pt}
\caption{\textbf{D1 factorial for the raw-patch composite (accuracy, \%).} All rows use
frozen patches and a fold-local classifier; no masks, part identities, local
projection, or foreground selection are used. Bold marks the best descriptor
within each backbone column.}
\label{tab:rawfactorial}
\begin{tabular}{lrr}
\toprule
Descriptor (global + local) & DINOv2-B & DINOv2-L \\
\midrule
Global only & 59.43 & 58.29 \\
Centroid only & 65.14 & 64.57 \\
Nearest only & \textbf{67.43} & 66.57 \\
No assignment (nearest + centroid) & 66.86 & 66.29 \\
Hungarian only & 65.43 & \textbf{68.00} \\
Raw-patch composite & 66.00 & 66.86 \\
\bottomrule
\end{tabular}
\end{table}

\setcounter{topnumber}{5}
\setcounter{bottomnumber}{3}
\setcounter{totalnumber}{8}
\renewcommand{\topfraction}{0.95}
\renewcommand{\bottomfraction}{0.90}
\renewcommand{\textfraction}{0.05}
\renewcommand{\floatpagefraction}{0.70}
\setlength{\floatsep}{8pt plus 2pt minus 2pt}
\setlength{\textfloatsep}{9pt plus 2pt minus 2pt}
\begin{table}[!htbp]
\renewcommand{\arraystretch}{0.96}
\centering
\small
\setlength{\tabcolsep}{6pt}
\setlength{\belowcaptionskip}{\abovecaptionskip}
\setlength{\abovecaptionskip}{0pt}
\caption{\textbf{Assembly101 external contrasts.} Both 700-pair subsets use
20,000 toy-cluster bootstrap resamples and disjoint toys.}
\label{tab:assembly101-contrasts}
\begin{tabular}{llrrr}
\toprule
Subset & Contrast & $\Delta$ (pp) & 95\% toy-cluster CI & $p$ \\
\midrule
A: 30 toy identities & Centroid $-$ global & +3.57 & $[1.11,6.06]$ & 0.0054 \\
A: 30 toy identities & Raw-patch composite $-$ centroid & +1.14 & $[-1.84,4.11]$ & 0.4733 \\
A: 30 toy identities & Raw-patch composite $-$ global & +4.71 & $[1.66,7.98]$ & 0.0014 \\
\midrule
B: 38 new toys & Centroid $-$ global & +2.00 & $[-0.59,4.73]$ & 0.1532 \\
B: 38 new toys & Raw-patch composite $-$ centroid & +0.29 & $[-2.35,2.77]$ & 0.8466 \\
B: 38 new toys & Raw-patch composite $-$ global & +2.29 & $[-0.91,5.26]$ & 0.1703 \\
\bottomrule
\end{tabular}
\end{table}

\begin{table}[!htbp]
\renewcommand{\arraystretch}{0.96}
\centering
\small
\setlength{\tabcolsep}{5pt}
\setlength{\belowcaptionskip}{\abovecaptionskip}
\setlength{\abovecaptionskip}{0pt}
\caption{\textbf{Assembly101 transition-concentration quartiles (accuracy,
\%).} Bold compares the three representations; C$-$G is centroid minus global.}
\label{tab:assembly101-concentration}
\begin{tabular}{lrrrrr}
\toprule
Concentration quartile & $n$ & Global & Centroid & \shortstack{Raw-patch\\composite} & C$-$G \\
\midrule
Q1 (distributed) & 83 & 78.31 & \textbf{86.75} & 85.54 & +8.43 \\
Q2 & 82 & 70.73 & \textbf{80.49} & 79.27 & +9.76 \\
Q3 & 82 & \textbf{73.17} & 68.29 & \textbf{73.17} & $-4.88$ \\
Q4 (concentrated) & 83 & \textbf{67.47} & 65.06 & 65.06 & $-2.41$ \\
\bottomrule
\end{tabular}
\end{table}

The analysis covers 330 adjacent-state negative pairs. Concentration is the
top-10\%-cell share of DINO patch-change energy. Controlling for mean change
magnitude, the cluster-bootstrap interaction is $-7.60\pp$ per concentration
SD (95\% CI $[-13.70,-2.67]\pp$, $p=0.0007$).

\section{Additional diagnostic baselines}
\label{app:controls}

\begin{table}[!htbp]
\renewcommand{\arraystretch}{0.96}
\centering
\small
\setlength{\tabcolsep}{5pt}
\setlength{\belowcaptionskip}{\abovecaptionskip}
\setlength{\abovecaptionskip}{0pt}
\caption{\textbf{Additional descriptor and training comparisons on D1 (accuracy, \%).} Bold marks the
highest value; supervision and feature resources differ across rows.}
\label{tab:controlappendix}
\begin{tabular}{lr}
\toprule
Descriptor or training configuration & D1 accuracy \\
\midrule
Global DINOv2-L & 58.29 \\
Global linear state distillation & 44.57 \\
Global + distilled state statistics & 51.71 \\
Local-slot BiGRU temporal student & 56.57 \\
Generic mask-affinity student & 54.29 \\
Frozen generic-mask feature fusion & 58.00 \\
\method{} part only & 65.33 \\
\method{} global + part & \textbf{67.62} \\
\bottomrule
\end{tabular}
\end{table}

These comparisons test state distillation, temporal modelling, mask affinity,
and frozen-mask features. The diagnostic baselines score below the
raw-patch composite.

\section{T1 transfer and seed-level details}
\label{app:t1}

Table~\ref{tab:t1appendix} reports T1 accuracy across seeds. At seed 53,
the soft adapter scores 46.88\% and fixed PartMetric fusion scores 49.69\%.

\begin{table}[H]
\centering
\scriptsize
\renewcommand{\arraystretch}{0.94}
\setlength{\belowcaptionskip}{\abovecaptionskip}
\setlength{\abovecaptionskip}{0pt}
\caption{\textbf{T1 PartMetric across seeds (accuracy, \%).} Bold compares
part-only and fusion; SD is population SD.}
\label{tab:t1appendix}
\begin{tabular}{lrrrr}
\toprule
Seed & Clip-global & Part & Fusion & Fusion $-$ global \\
\midrule
53 & 44.69 & 45.31 & \textbf{49.69} & +5.00 \\
54 & 44.69 & 47.19 & \textbf{47.81} & +3.13 \\
55 & 44.69 & 48.44 & \textbf{50.00} & +5.31 \\
\midrule
Mean $\pm$ SD & 44.69 & $46.98\pm 1.28$ & $\mathbf{49.17\pm 0.97}$ & $4.48\pm 0.97$ \\
\bottomrule
\end{tabular}
\end{table}

\end{document}

%% file: results/table_temporal_controls.tex
\begin{table*}[!htbp]
\centering
\small
\setlength{\tabcolsep}{5.5pt}
\setlength{\belowcaptionskip}{\abovecaptionskip}
\setlength{\abovecaptionskip}{0pt}
\caption{\textbf{D1 feature and matcher comparisons (accuracy, \%).}
Each input has a separately fitted classifier using the same questions,
product-disjoint folds, and frozen encoders. Bold marks the highest displayed
value. PartMetric uses additional training-only supervision.}
\label{tab:temporal-controls}
\begin{tabular}{lrr}
\toprule
Representation or matcher & DINOv2-L & DINOv2-B \\
\midrule
Clip-global vector & 58.29 & 59.43 \\
Clip-global + quadratic terms & 59.71 & 60.29 \\
Patch-derived frame mean & 58.86 & 59.43 \\
Patch-derived frame mean + standard deviation & 62.29 & 62.86 \\
Full frame-centroid statistics & 64.57 & 65.14 \\
Full frame-centroid statistics, reversed pairing & 64.57 & 62.86 \\
The same frame statistics from global tokens & 60.29 & 62.57 \\
DTW over frame centroids & 59.14 & 62.00 \\
ViSiL-style region--frame Chamfer & 66.86 & 66.57 \\
Raw-patch composite & 66.86 & 66.00 \\
\midrule
\method{} fusion, three-seed mean & $\mathbf{67.62\pm0.94}$ & $\mathbf{68.00\pm1.53}$ \\
\bottomrule
\end{tabular}
\end{table*}